\documentclass[letterpaper, 10 pt, conference]{ieeeconf}  

\IEEEoverridecommandlockouts                              

\usepackage{cite}
\usepackage{amsmath,amssymb,amsfonts}
\usepackage{algorithmic}
\usepackage{graphicx}
\usepackage{textcomp}
\usepackage{xcolor}
\def\BibTeX{{\rm B\kern-.05em{\sc i\kern-.025em b}\kern-.08em
    T\kern-.1667em\lower.7ex\hbox{E}\kern-.125emX}}
\begin{document}

\title{\LARGE \bf
Reinforcement Learning of Reduced-Order Models for Frontal-Plane Stability of Bipedal Systems
}

\author{Harsha Karunanayaka$^{1}$ \quad Mohammad H. Mahoor$^{2}$ \quad Matt H. Gordon$^{1}$
\thanks{}
\thanks{$^{1}$Harsha Karunanayaka and Matt H. Gordon is with Faculty of Mechanical Engineering, 
        University of Denver, Denver CO, USA.
        {\tt\small harsha.karunanayakamudiyanselage@du.edu, matthew.gordon@du.edu }}%
\thanks{$^{2}$Mohammad H. Mahoor is with the Department of Electrical and
Computer Engineering, University of Denver,
        Denver CO, USA.
        {\tt\small mohammad.mahoor@du.edu}}%
}

\maketitle

\begin{abstract}
Achieving stable bipedal locomotion in the frontal plane at low stride frequencies remains challenging, particularly as the complexity of the model increases. We introduce a reinforcement learning (RL) framework for shaping swing leg length trajectories in actuated spring loaded inverted pendulum (ASLIP) models without reference gaits, while lateral foot placement remains governed by a Raibert style controller. At the evaluated stride duration of $T=0.5$ s, the learned policies achieved fall free locomotion in all model configurations and reduced the impact forces associated with leg mass. The fixed hip model also exhibited a characteristic double hump ground reaction force profile consistent with human walking. Despite being trained without external disturbances, the learned policies exhibited inherent robustness to lateral perturbations, particularly for the actuated hip model with a lumped shank mass. Finally, a comparison with fixed trajectories optimized using the Covariance Matrix Adaptation Evolution Strategy (CMA-ES) showed that RL achieved a higher mean reward per step for the actuated hip models, while CMA-ES did not find a stable solution for the fixed hip model. These results highlight the benefit of state dependent trajectory adaptation over fixed trajectory optimization.
\end{abstract}

\section{Introduction}

Maintaining balance in both the sagittal and frontal planes is essential for stable bipedal walking. Human falls are often tied to a breakdown in medial-lateral balance, where posture and foot placement play a central stabilizing role \cite{mille2005age}. Similarly, achieving human like locomotion on bipedal robotic systems remains a significant challenge, as capturing these mechanisms is difficult. Model-based approaches \cite{posa2016optimization} have shown improvement in this direction. However, their heavy reliance on model dynamics to produce nominal trajectories can limit their adaptability when the real system deviates from the modeled one.

Lateral stability has traditionally been addressed using the Zero Moment Point (ZMP) and related balance criteria. ZMP based controllers regulate the Center of Mass (CoM) to maintain the ZMP within the support polygon, with applications to lateral walking and in place stepping \cite{kajita2019position,ito2008zmp}. Swing leg dynamics and angular momentum also play an important role in lateral balance. Seyde et al. \cite{8461140} incorporated angular momentum into an Instantaneous Capture Point (ICP) based trajectory generator for improved balance recovery, while Morimoto et al. \cite{7de9e7e7aa784c1e8f9fa707179496b7} used Center of Pressure (CoP) feedback with coupled oscillators to generate biologically inspired locomotion. Despite these advances, such approaches generally rely on predefined models or trajectory structures, motivating more adaptive learning based methods.

\begin{figure}
    \centering
    \includegraphics[width=0.8\linewidth]{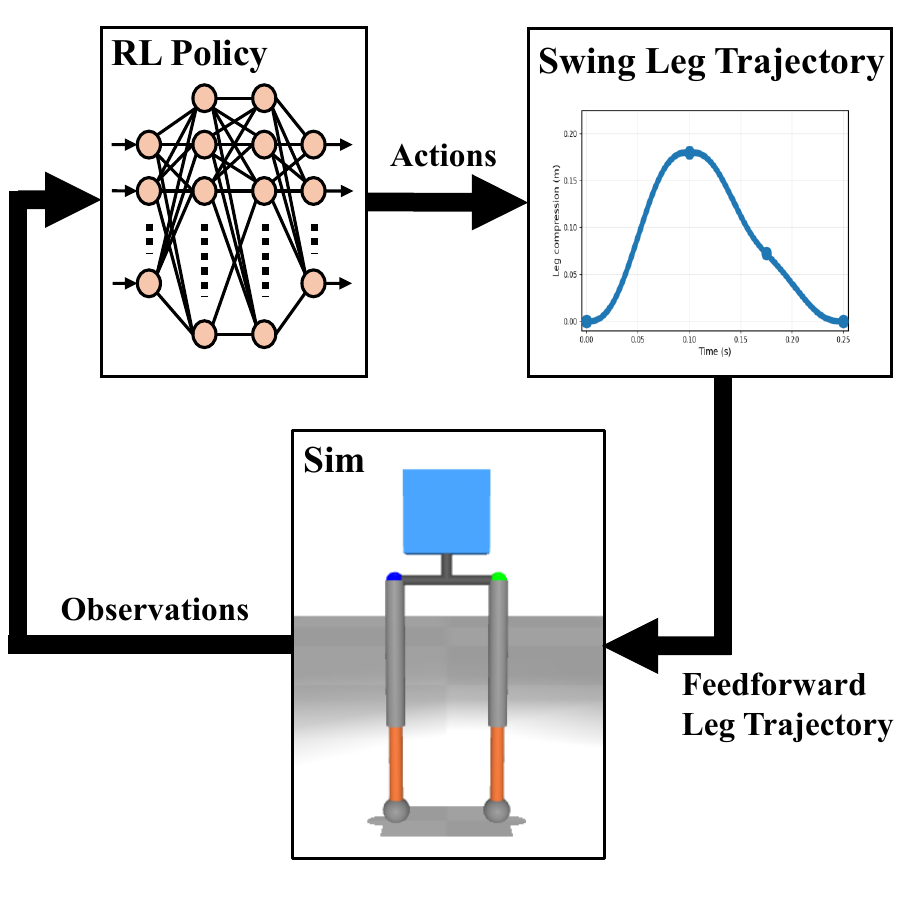}
    \caption{Proposed RL approach for the reduced-order model: the policy network takes the observations as input and outputs an action that modifies the nominal swing leg trajectory, which is then fed into the reduced-order model simulated in MuJoCo environment as a feedforward leg trajectory for its spring-damper dynamics. }
    \label{fig:PROPOSED_APPROACH}
\end{figure}

Reinforcement learning (RL) offers an alternative paradigm that does not require an explicit model of the system dynamics, instead learning control policies directly through interaction with the environment. Consequently, the deep neural network that represents the learned policy can implicitly capture the underactuated, hybrid, nonlinear, and unstable properties inherent in these systems. However, most Deep Reinforcement Learning research on bipedal locomotion has mainly emphasized achieving variable walking speeds and disturbance robustness \cite{green2021learning,xie2018feedback,duan2021learning}, while strategies for frontal-plane balance have been comparatively underexplored. Moreover, the robots typically used in these studies are often non-anthropomorphic, featuring lightweight legs and mass concentrated near the pelvis, which likely de emphasizes swing leg dynamics, although the angular momentum of heavier legs can substantially affect balance \cite{seyde2018inclusion}. Similarly, prior work frequently relies on reference trajectories produced by reduced-order models simplified approximations of full body dynamics such as the linear inverted pendulum \cite{castillo2023template} or the spring loaded inverted pendulum \cite{green2021learning,xie2018feedback,duan2021learning} that the policy is trained.

\begin{figure}
    \centering
    \includegraphics[width=0.8\linewidth]{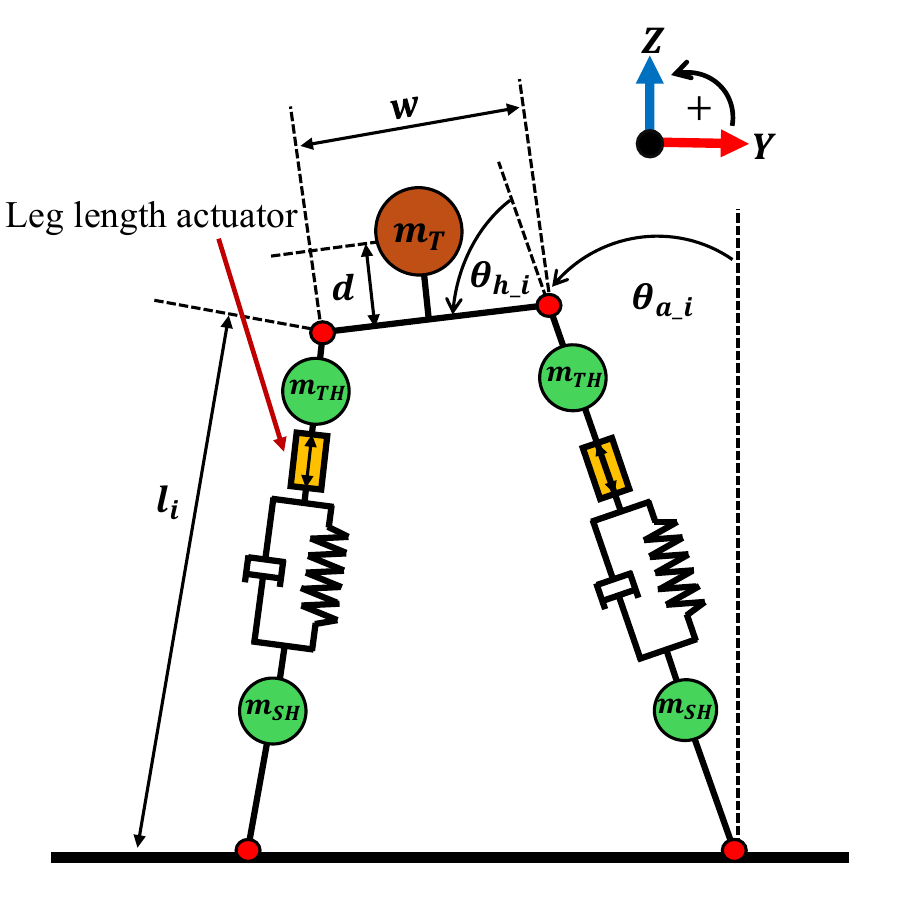}
    \caption{Extended version of the frontal-plane SLIP model with compliant, massed legs. Model parameters and variables: torso mass $m_T$, thigh mass $m_{TH}$, shank mass $m_{SH}$, leg stiffness $k$, leg damping $b$, hip width $w$, offset of the torso mass from the hip center $d$, leg length $l_i$, ankle joint angle $\theta_{a_i}$, and hip joint angle $\theta_{h_i}$. The index $i$ refers to the leg (left or right).}
    \label{fig:SLIP_MODEL}
\end{figure}

The main contributions of this work are:
\begin{enumerate}
\item We extend the three knot swing leg trajectory of \cite{11614816} with an additional knot and temporal offset learned using RL without reference gait imitation.
\item We implement the reduced-order models in MuJoCo with compliant contact, allowing ground reaction forces to emerge from contact dynamics.
\item We use a high level action representation that updates the swing leg trajectory once per half stride, reducing the control update frequency compared with continuous control approaches.
\item We demonstrate stable stepping across fixed  and actuated hip models while reducing touchdown impact forces associated with non-negligible leg mass, which can increase mechanical stress, damage actuators and structural components, and compromise locomotion stability.
\end{enumerate}

The remainder of this paper is organized as follows. Section II reviews related work, Section III describes the bipedal models and RL formulation, Section IV presents the results, and Section V concludes the paper.

\section{Related Work}

\subsection{Reduced-Order Models in Bipedal Locomotion}
Simplified dynamical models, such as the massless-leg spring-loaded inverted pendulum (SLIP), are commonly employed to characterize the core mechanics and stability features of biological walking \cite{full1999templates,chen2020optimal}. Although these models omit swing leg dynamics and angular momentum effects, they nonetheless reproduce the dominant center of mass behavior underlying locomotion and therefore offer valuable insight into gait stability. In addition, reduced-order models have frequently provided both the conceptual basis and the analytical starting point for designing and controlling full-order robotic systems \cite{rezazadeh2020control,green2021learning,xie2018feedback,duan2021learning}.

A similar control approach within the SLIP framework drives the model using a periodic leg-length command inspired by the flexion--extension patterns observed in animal locomotion. The command is defined in an open-loop (feedforward) manner rather than being computed from state feedback \cite{rezazadeh2015spring}. This concept was later developed into the forced-oscillation control strategy in \cite{rezazadeh2020control}, where stability guaranties were established and the method was experimentally validated in walking trials. In \cite{11614816}, we extended this approach to frontal-plane SLIP models with both massless and non-negligible leg mass to identify the minimum stride frequency required for stable locomotion with minimal active control. The models remained stable at higher stride frequencies but became unstable at lower frequencies, even with feedback-based joint controllers. Furthermore, introducing leg mass resulted in larger touchdown impact forces, highlighting an additional challenge when extending this approach to more realistic bipedal systems.

\subsection{Reinforcement Learning with Reduced-Order Models}
Over the past few years, reinforcement learning (RL) has enabled stable and compliant locomotion in bipedal robots. Xie et al. \cite{xie2018feedback} formulated feedback control as an RL problem, learning robust locomotion for Cassie by imitating a single reference trajectory. To accommodate different walking speeds, the reference was scaled, potentially producing physically infeasible trajectories and unstable training at higher speeds. Green et al. \cite{green2021learning} addressed this limitation using a reduced order model library that provides optimized reference trajectories for different commanded velocities, demonstrating accurate speed tracking in both simulation and hardware experiments on Cassie. Li et al. \cite{li2025reinforcement} introduced a unified RL framework enabling Cassie to walk, run, jump, and stand using a single dual history policy with strong sim to real transfer. However, the policy still outputs joint-level positions, extending the direct high frequency control strategy of \cite{green2021learning,xie2018feedback} to a broader range of behaviors rather than adopting a higher level action representation. Similarly, Hu et al. \cite{HU2026105622} combined SLIP inspired feedforward control with RL based feedback for agile jumping, where RL primarily refines a precomputed trajectory rather than generating or shaping the trajectory itself.

Learning joint-level controllers or trajectories comes with a limitation: training them to meet core goals in bipedal locomotion such as precise foot placement and suitable ground reaction forces (GRF)  can be difficult. To address this issue, Duan et al. \cite{duan2021learning} propose learning a task space policy that produces task space actions, together with a model based inverse dynamics controller that maps those actions to joint-level commands. This approach has demonstrated higher sample efficiency than fully learned joint-level policies. Similarly, Castillo et al. \cite{castillo2023template} show that a reduced order model angular momentum-based Linear Inverted Pendulum inspired task space learning can track a broad range of walking speeds while preserving stability and robustness, even under adversarial conditions. They formulate the problem as a two level architecture: a higher-level RL-based planning policy and a lower level model based controller that tracks the desired task-space trajectories.

Although reinforcement learning has yielded progressively more capable locomotion policies for full humanoid robots, these methods often entangle many degrees of freedom, which obscures the particular mechanisms responsible for lateral stability. In our earlier work \cite{11614816}, we examined the minimum stride frequency needed for frontal plane stability using a fixed swing leg trajectory defined by analytical parameterization. However, for the stride time used in the present study, this fixed reference becomes unstable for every model configuration, indicating that an additional stabilizing mechanism is required beyond the preset trajectory form. Here, we explore whether learning can provide this correction while remaining within the same interpretable framework that isolates the frontal-plane dynamics introduced previously.

\section{Methods}

\begin{figure}[t]
    \centering
    \includegraphics[width=0.9\linewidth]{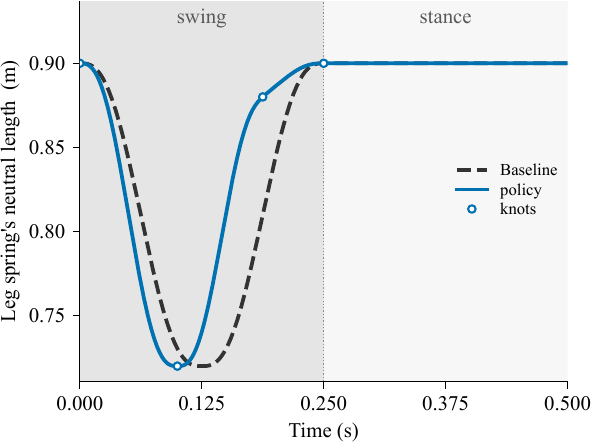}
    \caption{Neutral length of the leg spring over stride time $T = 0.5$ seconds. The nominal profile (dashed) is a spline through three knots, symmetric about midswing; the policy profile (solid) has a fourth knot, which lets the shortening peak earlier and the return to nominal happen sooner. Retraction is limited to $0.18$m, 1/5 of the nominal rest length $l_0 = 0.9$m, and is zero throughout stance ($t \geq 0.25$s).}
\label{fig:leg_trajectory}
\end{figure}

\subsection{System Description}

We employ the extended frontal plane SLIP model from \cite{11614816}, based on the forced oscillation extension of the SLIP framework. Each leg consists of a spring, damper, and leg length actuator, with the axial leg force given by
\begin{equation}
F_L=k(l_n-l)+b(\dot{l}_n-\dot{l}),
\label{eq:legforce}
\end{equation}
\noindent where $l$ is the leg length and $l_n(t)$ is the time varying neutral length. Fig.~\ref{fig:SLIP_MODEL} illustrates the model and its parameters.

We consider three model configurations. The fixed hip and actuated hip model with lumped shank mass follow the configurations introduced in \cite{11614816}, while the third configuration introduced here redistributes the leg mass between the thigh and shank to provide a more realistic mass distribution. All configurations use a total body mass of 70 kg and a nominal leg length of 0.9 m, with dimensions closely aligned with our anthropomorphic bipedal robot, Mithra \cite{robotics14030028}. The thigh and shank have equal lengths, with point masses located at one half and one quarter of their respective segment lengths. The leg stiffness and damping ratio are 8 kN/m and 0.1, respectively, with maximum compression limited to one fifth of the nominal leg length. The hip joints are located 0.18 m from the torso centerline, with a 0.2 m vertical offset between the hip axis and torso center of mass.

In the fixed hip model, the legs have negligible mass and remain perpendicular to the hip, with balance provided by ankle actuation and axial leg forces. In the first actuated hip model, 30\% of the total body mass is assigned to the legs and lumped at the shank. In the new distributed mass configuration, the same 30\% leg mass is redistributed as 20\% at the thigh and 10\% at the shank. Lateral foot placement is determined using a Raibert style controller~\cite{raibert1984experiments} based on the torso velocity error at the end of the stance.

The analysis is restricted to stepping in place in the frontal plane, motivated by \cite{rezazadeh2020control}, which showed that frontal and sagittal plane stability can be treated independently under the forced oscillation walking paradigm. All models are implemented in MuJoCo \cite{6386109} using the compliant contact formulation described in the Introduction.

\subsection{Leg Length Trajectory Parameterization}
\label{sec:trajectory}

The neutral length of the spring of each leg is defined as $l_{\mathrm{n},i}(t)=l_0-\Delta_i(t)$, where $l_0=0.9$~m and $\Delta_i\in[0,l_0/5]$. Retraction is applied only during swing and set to zero during stance, preserving the passive stance dynamics. We extend the three knot swing leg trajectory from \cite{11614816}, defined by swing onset, maximum compression, and touchdown, to four knots by introducing an additional knot along the descending segment. Swing onset and touchdown occur at full extension with zero velocity. For interior knots, velocities and accelerations are determined using the Fritsch Carlson monotone tangent scheme to prevent overshoot between neighboring knots. Fig.~\ref{fig:leg_trajectory} compares a learned trajectory with the fixed baseline at the same stride duration.

\subsection{Active Joint Control}
In prior work \cite{11614816}, we demonstrated that maintaining stability at low stride frequencies depends on active joint regulation, which increases energy use relative to feedforward or purely feedback-based stabilization. Therefore, basic Proportional-Derivative control (PD) at the joint-level was included in every variant of the model. For the stance leg, the ankle controller drove the leg toward an upright reference with $K_P=200$ Nm/rad, and $K_D$ was chosen to yield a damping ratio of 1; in contrast, swing leg ankle actuation was disabled. In configurations with hip actuation, the hip proportional gain was raised to $K_P=2000$ Nm/rad and $K_D$ was again tuned for a damping ratio of 1 to enhance foot-placement tracking and torso stabilization. Concretely, the stance-leg hip controller regulated the torso to a zero-lean target, while the swing leg hip controller controlled lateral foot placement. During double support, both hip controllers were turned off to avoid conflicting control inputs that could destabilize the system.

\subsection{Learning Algorithm}

A fixed stride duration of $T=0.5$ seconds, corresponding to a swing duration of $0.25$ seconds, was selected to evaluate locomotion at a lower stepping frequency. Preliminary simulations showed that the fixed-hip model with the baseline trajectory maintained the 120 step horizon only for stride durations of approximately $T=0.3$ seconds. Thus, $T=0.5$ seconds provides a challenging condition for evaluating whether the adaptation to the learned trajectory can recover stable locomotion at a lower step frequency.

We employed Proximal Policy Optimization (PPO) \cite{schulman2017proximal} using the Stable Baselines3 (SB3) implementation \cite{raffin2021stable}, which has demonstrated strong performance in bipedal locomotion \cite{green2021learning,xie2018feedback}. The policy uses a fully connected neural network with two 128 unit hidden layers and ReLU activations. Training uses eight parallel environments, each collecting 2400 timesteps per rollout, yielding 19,200 transitions per policy update. Each update consists of four epochs with a mini-batch size of 800 and a clipping parameter of 0.2. The learning rate is linearly decayed from $1\times10^{-3}$ to $5\times10^{-5}$ to enable larger initial updates and more stable optimization near convergence.

\subsection{Policy Inputs and Action Space}
The policy observation ($\mathbf{S}$) and action ($\mathbf{A}$) spaces are defined according to the model configuration. The observation vector includes stance and swing leg compression and velocity, torso orientation and angular velocity, lateral torso position and velocity relative to the stance foot, torso height and vertical velocity, and foot-contact states. For the actuated-hip models, hip angles and angular velocities are additionally included, resulting in $\mathbf{S}\in\mathbb{R}^{16}$, compared with $\mathbf{S}\in\mathbb{R}^{12}$ for the fixed-hip model. For all configurations, the action $\mathbf{A}\in\mathbb{R}^{3}$ parameterizes the swing leg trajectory by specifying the timing of the second and third knots and the value of the third knot. Observations are normalized to $[-1,1]$, while actions are generated in $[-1,1]$ and mapped to their physical bounds before execution, improving numerical consistency during training.

\subsection{Reward Function}

The reward function enhances learning and encourages the model to exhibit the desired behavior by aggregating several sub-reward components. Since the model is trained without access to optimized reference trajectories, it is crucial to incorporate reward terms that steer learning toward the intended outcomes. The reward design therefore mirrors the central objective of this work: maintaining the robot’s balance to prevent falls during low-frequency stepping, while simultaneously minimizing the ground reaction forces produced in the process. The final reward function applied during training is expressed as follows.

\begin{equation}
\begin{split}
r_{\mathrm{total}} ={}&
0.20\,r_{\mathrm{torso\text{-}angular\text{-}velocity}}
+ 0.20\,r_{\mathrm{lateral\text{-}velocity}} \\
& + 0.20\,r_{\mathrm{torso\text{-}lean}} + 0.15\,r_{\mathrm{leg\text{-}velocity}}
+ 0.075\,r_{\mathrm{F\text{-}rate}}\\
&+  0.075\,r_{\mathrm{F\text{-}peak}} +  0.05\,r_{\mathrm{touchdown}}
+ 0.05\,r_{\mathrm{F\text{-}RMS}} .
\end{split}
\label{eq:total_reward}
\end{equation}

Each reward term is defined using a threshold free exponential form, $r_i=\exp(-k_i x_i/s_i)$, where $x_i$ is the penalized quantity, $s_i$ is a normalization constant and $k_i$ controls sensitivity. As $x_i$ approaches zero, the reward increases smoothly, avoiding gradient cutoffs associated with hard threshold criteria. The normalization constants $s_i$ were set to the median of each metric's empirical distribution obtained from random action rollouts, providing a data driven scale that is less sensitive to outliers and avoids manually selected \textit{acceptable} bounds. Separate rollouts were used to determine the normalization constants for the fixed-hip model, while a common set of normalization constants was used for both actuated hip models to maintain consistent reward scaling between these configurations. Table~\ref{tab:reward_terms} lists the metrics, scales, and weights, and the total reward is calculated as their weighted sum (Eq.~\ref{eq:total_reward}).

\begin{table}[htbp]
\caption{Reward Components}
\begin{center}
\begin{tabular}{|c|c|}
\hline
\textbf{Component} & \textbf{Definition} \\
\hline
$r_\text{F-rms}$ & $\exp\left(-F_\text{rms} / s_\text{F-rms}\right)$ \\
\hline
$r_\text{F-rate}$ & $\exp\left(-\text{Loading rate} / s_\text{F-rate}\right)$ \\
\hline
$r_\text{F-peak}$ & $\exp\left(-F_\text{peak} / s_\text{F-peak}\right)$ \\
\hline
$r_\text{touchdown}$ & $\exp\left(-\text{Touchdown velocity} / s_\text{touchdown}\right)$ \\
\hline
$r_\text{torso-lean}$ & $\exp\left(-3\,\theta_\text{rms} / s_\text{lean}\right)$ \\
\hline
$r_\text{torso-angular-velocity}$ & $\exp\left(-3\,\dot\theta_\text{rms} / s_\text{ang-vel}\right)$ \\
\hline
$r_\text{lateral-velocity}$ & $\exp\left(-3\,v_{y,\text{rms}} / s_\text{y-drift}\right)$ \\
\hline
$r_\text{leg-velocity}$ & $\exp\left(-3\,v_{\text{leg,peak}} / s_\text{velocity}\right)$ \\
\hline
\end{tabular}
\label{tab:reward_terms}
\end{center}
\end{table}

The four ground reaction force terms discourage harsh, poorly controlled impacts: $r_\text{F-rms}$ penalizes sustained force, $r_\text{F-peak}$ the largest spike, $r_\text{F-rate}$ rapid force rise (linked to harder impacts even at the same peak), and $r_\text{touchdown}$ the leg’s contact velocity, targeting impact cause rather than only force. The other four terms promote frontal-plane stability: $r_\text{torso-lean}$ penalizes sustained torso tilt, $r_\text{torso-angular-velocity}$ rapid rotation that tilt alone can miss, $r_\text{lateral-velocity}$ sideways torso drift, and $r_\text{leg-velocity}$ overly high commanded leg speeds between trajectory knots, avoiding aggressive swings that are hard to track in hardware.

\subsection{CMA-ES Baseline}

To evaluate whether stable locomotion can be achieved using a fixed trajectory parameterization, we use CMA-ES as a non-learning baseline that optimizes the same three trajectory parameters and reward function used by the RL policy. Unlike RL, which updates these parameters every half stride based on the current state, CMA-ES applies a single optimized parameter vector throughout the episode. For each model configuration, CMA-ES was run using 20 independent seeds, with each candidate evaluated over five episodes during optimization. The best candidate from each seed was then evaluated over 30 episodes using the same 120-step horizon and fall criteria as the RL evaluation, with a survival rate of at least 90\% considered a stable solution. As an additional ablation, each trained RL policy was evaluated using the mean of its nominal actions as a fixed parameter vector throughout the gait, removing state dependent trajectory adaptation.

\section{Results}

\begin{figure}[t]
    \centering
    \includegraphics[width=0.8\linewidth]{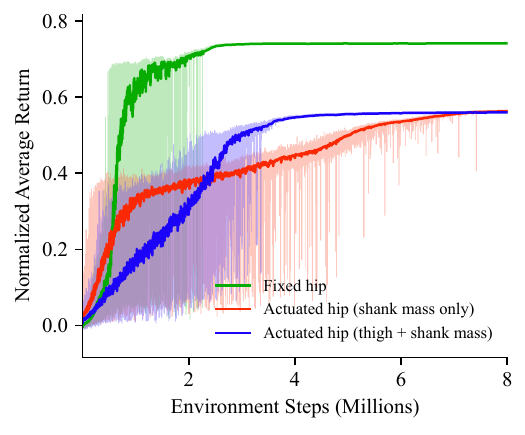}
    \caption{Learning curves of the policies across the three model configurations, for a stride duration of $T = 0.5$ seconds. Note that the maximum achievable average return is 1.}
\label{fig:normalized_return}
\end{figure}

\subsection{Learning Curves}
All configurations were trained from scratch with randomly initialized policy parameters and without reference trajectories. To isolate frontal-plane locomotion, motion along the forward (\(X\)) direction was constrained. At each step, the policy selected the swing leg trajectory parameters while maintaining a fixed stride duration of \(T=0.5\) seconds. Each episode was simulated for up to 120 steps, corresponding to 60 strides, and all policies were trained for a maximum of \(8\times10^{6}\) training steps. Training required approximately 17 hours for the fixed-hip model and 20 hours of wall-clock time for each actuated-hip model on a PC equipped with a 9 core Intel CPU.

Fig.~\ref{fig:normalized_return} presents the normalized average return over the course of training for the three model setups. The fixed-hip policy converges to a plateau near 0.75, while both actuated-hip policies settle at roughly 0.56. The fixed-hip model also converges more quickly, reaching its plateau after about \(3\times10^{6}\) training steps. By contrast, the actuated-hip models take longer to achieve their plateaus because the added leg masses increase the system’s dynamic complexity. Within the actuated-hip cases, the configuration with a lumped shank mass shows slower policy learning than the configuration with distributed thigh and shank masses.

\subsection{Nominal Gait Performance}

\begin{figure}[t]
    \centering
    \includegraphics[width=0.8\linewidth]{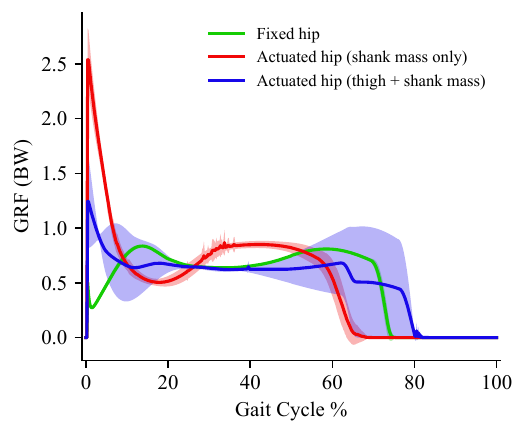}
    \caption{Mean GRF profiles of the trained policies for each model configuration. Data were collected over 100 evaluation episodes, using the final 60 steps of each episode to exclude the initial transient. Profiles are presented from touchdown to the subsequent touchdown, with data from both legs pooled}
\label{fig:GRF_plot}
\end{figure}

To determine the baseline reliability of each learned gait before assessing other robustness characteristics, we ran each policy for 100 independent episodes using stochastic action sampling from the trained policy, with random seeds. Every episode began from the same fixed initial pose: a double-support stance with all joint angles set to zero, and was simulated for up to 120 steps (60 strides). An episode was labeled a failure if the torso height dropped below half the nominal leg length or if the torso tilt surpassed $30^\circ$. All three models showed a 0\% failure rate, successfully completing the entire 120 step horizon in all 100 episodes.

Fig.~\ref{fig:GRF_plot} shows the mean GRF profiles obtained from the models using the learned policies. The fixed-hip model exhibits the characteristic double hump profile commonly observed in human walking, with both peaks having comparable magnitudes below $1$ BW. In contrast, the two actuated-hip configurations do not exhibit a distinct double hump pattern. The actuated-hip model with shank mass shows the largest touchdown impact, reaching approximately $2.5$ BW, whereas redistributing the leg mass between the thigh and shank reduces this peak to approximately $1.25$ BW and results in a relatively flat GRF profile throughout stance. However, the distributed mass model exhibits greater GRF variability than the other configurations, as indicated by its larger standard deviation. The lower variability of the fixed-hip and shank mass models indicates more consistent stride to stride force patterns, supporting more repeatable periodic gait behavior.

\subsection{Long Horizon Stability}
To determine whether the learned policies settle into self sustaining periodic gaits beyond the nominal evaluation window, each policy was additionally tested for 20 episodes, each consisting of 1200 simulation steps i.e., \(10\times\) the nominal evaluation length. The identical failure criterion was used for extended runs. All three model variants recorded a \(0\%\) fall rate, matching their nominal results and indicating that the learned gaits remain stable over much longer time horizons without showing delayed failure behaviors.

\subsection{Disturbance Rejection}
In addition, we evaluated the learned policies under external disturbances by applying a single lateral push to the torso during each episode. A set of 100 push magnitudes was sampled from $F_{\mathrm{perturb}}\sim\mathcal{U}(0,150)$ N, with the lateral push direction randomly selected for each perturbation. Each set of 100 perturbations was evaluated at three durations, $t_p\in{0.05,,0.075,,0.10}$ s. The same perturbation magnitudes and directions were used across all model configurations for consistent comparison. Thus, each model was evaluated over 300 episodes, and the resulting fall rates are reported in Table~\ref{tab:disturbance_results}.

\begin{table}[htbp]
\caption{Fall Rate Under Lateral Torso Perturbations During Disturbance Evaluation}
\begin{center}
\begin{tabular}{|c|c|c|c|}
\hline
\textbf{Model} &
\multicolumn{3}{c|}{\textbf{Fall Rate (\%)}} \\
\cline{2-4}
&
\textbf{\textit{0.05 s}} &
\textbf{\textit{0.075 s}} &
\textbf{\textit{0.10 s}} \\
\hline
fixed-hip & 52 & 69 & 76 \\
\hline
Actuated-hip (Shank mass only)  & 1 & 4 & 13 \\
\hline
Actuated-hip (Thigh + Shank mass)  & 21 & 27 & 30 \\
\hline
\end{tabular}
\label{tab:disturbance_results}
\end{center}
\end{table}

For the fixed hip model, the fall rate increased from 52\% at a perturbation duration of 0.05 seconds to 69\% and 76\% at 0.075 seconds and 0.10 seconds, respectively. This increasing fall rate suggests that ankle control alone becomes less effective as the disturbance duration increases, particularly without active foot placement. In contrast, the actuated hip model with shank mass maintained substantially lower fall rates of 1\%, 4\%, and 13\% across the three durations, indicating greater disturbance tolerance with active foot placement. The distributed thigh and shank mass model showed intermediate performance, with fall rates ranging from 21\% to 30\%.

\subsection{Comparison with Fixed Action Baselines}

To assess the benefit of state dependent trajectory adaptation, the RL policies were compared with the fixed trajectory solutions obtained using CMA-ES and with fixed actions derived from the mean actions of the trained RL policies. CMA-ES did not identify a stable solution for the fixed-hip model across the 20 independent searches. In contrast, stable solutions were obtained in 10 of 20 searches (50\%) for each of the two configurations of the actuated-hip. This indicates that a fixed, optimized trajectory can achieve stable locomotion for the actuated-hip models, although stable solutions were not consistently obtained across CMA-ES searches.

As shown in Table~\ref{tab:Baseline_Comparison}, the RL policy achieved a mean reward per step of 0.7411 for the fixed-hip model, for which CMA-ES did not find a stable solution. For the shank mass and distributed mass models, RL increased the mean reward over CMA-ES by 32.6\% and 23.4\%, respectively. Replacing the RL policy output with its mean nominal action resulted in a 0\% survival rate for all three configurations. Together, these results show that although optimized fixed trajectories can achieve stable locomotion in the actuated-hip models, state dependent trajectory adaptation achieves higher reward and is necessary to reproduce the stable gaits generated by the RL policies.

\begin{table}[htbp]
\caption{Mean Reward per Step for RL and CMA-ES }
\begin{center}
\begin{tabular}{|c|c|c|}
\hline
\textbf{Model} &
\multicolumn{2}{c|}{\textbf{Mean Reward per Step}} \\
\cline{2-3}
&
\textbf{\textit{RL}} &
\textbf{\textit{CMA-ES}} \\
\hline
fixed-hip & 0.7411 & N/A \\
\hline
Actuated-hip (Shank mass only) & 0.5729 & 0.4329 \\
\hline
Actuated-hip (Thigh + Shank mass) & 0.5399 & 0.4375 \\
\hline
\end{tabular}
\label{tab:Baseline_Comparison}
\end{center}
\end{table}


\section{Conclusion}
In this work, we presented an RL based approach for learning swing leg trajectories for stable frontal plane bipedal locomotion using reduced order models. At $T=0.5$ s, the fixed baseline was unstable across all configurations, whereas the learned policies achieved stable locomotion and reduced touchdown impact forces, with the fixed-hip model also exhibiting GRF characteristics consistent with human walking. CMA-ES produced stable fixed trajectories for the actuated hip models but achieved lower rewards than RL, while using the mean RL action resulted in failure across all configurations, highlighting the benefit of state dependent trajectory adaptation. The learned policies also exhibited robustness to unseen lateral perturbations, particularly for the actuated hip model with shank mass.

This study is limited to reduced order simulations at $T=0.5$ s. Future work will investigate transfer to full order simulations and physical bipedal systems while accounting for actuator dynamics, sensor noise, friction, and other modeling discrepancies.

\section*{Acknowledgment}
The authors thank Dr.Siavash Rezazadeh for valuable discussions and feedback on this work.

\bibliography{references}
\bibliographystyle{IEEEtran}

\end{document}